\documentclass[conference]{IEEEtran}
\IEEEoverridecommandlockouts

\usepackage{lipsum}
\usepackage{cite}
\usepackage{amsmath,amssymb,amsfonts}
\usepackage{algorithmic}
\usepackage{graphicx}
\usepackage{textcomp}
\usepackage{xcolor}
\usepackage{varwidth}
\usepackage{tabularx}
\usepackage{ragged2e} 
\usepackage{booktabs}
\usepackage{multirow}   
\usepackage{siunitx}
\usepackage{enumitem}
\usepackage{makecell}
\usepackage{colortbl}
\usepackage{multirow}
\usepackage{hhline}
\usepackage{layouts}
\usepackage{threeparttable}

\def\BibTeX{{\rm B\kern-.05em{\sc i\kern-.025em b}\kern-.08em
    T\kern-.1667em\lower.7ex\hbox{E}\kern-.125emX}}
\usepackage{xcolor} 
\newcommand{\eg}{{\it e.g. }}
\newcommand{\ie}{{\it i.e. }}

\renewcommand{\baselinestretch}{0.975}
\newcommand{\bea}{\begin{eqnarray}}
\newcommand{\eea}{\end{eqnarray}}

\newcommand{\beas}{\begin{eqnarray*}}
\newcommand{\eeas}{\end{eqnarray*}}
\begin{document}

\title{Exploring Factors in Physical Therapist-Patient Interaction for Neurorehabilitation Robotics 

\thanks{\textsuperscript{1} are with the Human Robotics Laboratory, Department of Mechanical Engineering. \textsuperscript{2} is with the Melbourne School of Health Sciences. \textsuperscript{1,2} are affiliated with the University of Melbourne.}

\author{\IEEEauthorblockN{Jia Quan Loh\textsuperscript{1}, Vincent Crocher\textsuperscript{1}, Marlena Klaic\textsuperscript{2}, Denny Oetomo\textsuperscript{1}, Ying Tan\textsuperscript{1}}}

\thanks{This work was supported by the Rejane Langlois Travel Bursary and Graeme Clark Institute Travel Support Scheme. } 
\thanks{Correspondence: \textcolor{blue}{jqloh@student.unimelb.edu.au}} 
}

\maketitle
\begin{abstract}
Rehabilitation robots help neurologically impaired individuals to practise repeated movements during therapy. Robot-mediated physical human–human interaction (RHHI) allows therapists to guide patient movement and measure interactions via a robot, but applying that guidance under changed task conditions require new demonstrations. Enabling unsupervised robot performance that resembles how therapists perform under various conditions requires understanding the underlying physical therapist-patient interaction. To address this, we first reviewed clinical literature and stroke rehabilitation guidelines to identify factors that shape hands-on guidance and compared these factors with common inputs used in RHHI experiments. We then reanalysed an existing dataset, consisting of seven physiotherapy trainee pairs role-playing therapists and patients, to compare the reconstruction of therapist-applied torques in held-out task variations using five input sets: joint position, joint velocity, and time individually, joint position with velocity, and all three together. While even the best reconstructions fell outside the variability observed across repeated demonstrations of each trainee, combining joint position and velocity reconstructed torques more accurately than any single input, with little added benefit after including time. These findings support using both joint position and velocity as inputs when learning hands-on guidance across variations of upper-limb rehabilitation tasks.
\end{abstract}

\begin{IEEEkeywords}
Neurorehabilitation, Physical therapist-patient interaction, Robot-mediated rehabilitation, Learning-from-Demonstration
\end{IEEEkeywords}
\section{Introduction}

Robot-assisted rehabilitation enables neurologically impaired individuals to perform more repetitions of a task during therapy~\cite{rehabrob_mehrholz}, supporting motor improvement~\cite{dose_efficacy_schneider} while reducing the need for therapists to assist with each repetition~\cite{relieve_tao}. Their introduction as neurorehabilitation tools was thus expected to provide improved clinical benefit over conventional therapy by increasing the rehabilitation dose provided (both in intensity and duration), the consistency of interaction and patient motivation (through assistance or gamification). However, studies have reported limited clinical gains~\cite{ratuls_rodgers,rehabrob_mehrholz} for robotic assistance, even when incorporated into evidence-based interventions (\eg \textit{task-specific training}~\cite{tst_rozevink}).

One possible explanation lies in how robots physically guide patients. Early rehabilitation robots typically guided patients through simplified, repetitive movements with rigid interactions, while leaving limited scope for therapist expertise to personalise guidance~\cite{phrhi_just,phrhi_hasson,phrhi_vianello}. Robot controllers inspired by neuromotor recovery principles, such as assist-as-needed schemes~\cite{aan_reinkensmeyer}, were designed to provide more adaptive training environments \cite{rbt_control_rehab_dalla,rbt_control_rehab_baster}. Even with adaptation, the predefined rules of such controllers may capture only the deterministic behaviour of how therapists guide patients\cite{phrhi_hasson}, leading to patient habituation. This contrasts with the variable nature of therapist-provided interactions that counteracts the habituation~\cite{phrhi_hasson}, which may explain the limited outcomes seen in robot rehabilitation approaches despite the intensity provided.

In response, a therapist-centred approach recently coined Robot-mediated Physical Human-Human Interaction (RHHI) was introduced~\cite{phrhi_vianello}. Therapists can tailor their guidance or shape patient movement through a robot~\cite{phrhi_vianello}, and the robot records the interaction for later reproduction~\cite{phrhi_just}. When task conditions change, however, the therapist may need to demonstrate the necessary guidance again. Reproducing therapist guidance unsupervised across task variations \cite{hhi_johnson} requires understanding the dynamics of physical therapist-patient interaction that inform how the therapist intervenes~\cite{hhi_sawers,hhi_jarrasse}. Hence, we ask, which factors guide therapists' physical interactions with patients and which measurable signals best represent such factors across unseen variations of a demonstrated task?

To address these questions, we first analyse clinical literature and national rehabilitation guidelines to identify factors shaping hands-on guidance. We compare them to rehabilitation robotics approaches that propose physical therapist-patient interaction models, and identify the alignment between clinical insights and robotic approaches. We then reanalyse an existing dataset of physical interactions during simulated upper-limb neurorehabilitation sessions~\cite{tpgmm_loh} to compare available input factors that best drive the physical therapist expertise on variable, upper-limb neurorehabilitation exercises. Using the Look-Up Table (LUT) method, we compare five input sets drawn from joint position, velocity, and time and evaluate how accurately each input set reconstructs therapist-applied joint torques in unseen task variations.

\section{Factors Influencing Physical Therapist-Patient Interaction}
\label{litrev}

From a structured review of two separate corpus, we 1) identified clinical factors that guide physical therapist–patient interaction in neurorehabilitation and 2) examined how existing rehabilitation robotics models represent those factors.

\subsection{Clinical Insights}
Identifying clinical factors that drive physical therapist-patient interaction in neurorehabilitation is hindered by the lack of clear descriptions and guidelines~\cite{therapist_guideline_vDellen}. The lack of adherence to standardised context when describing, evaluating and reporting interventions  \cite{therapist_guideline_yamato} further contributes to this gap. Hence, a structured review of empirical literature on physiotherapy practices and selected national guidelines on stroke rehabilitation was conducted to identify the factors governing physical interaction during rehabilitation.

Electronic Google Scholar searches were performed using combinations of the following terms: ``\textit{physical interaction}", ``\textit{hands-on}", ``\textit{manual}", ``\textit{physical guidance}", ``\textit{physical intervention}", each paired with ``\textit{physiotherapy practice}". Identified papers and relevant cited references were screened for relevance to neurorehabilitation specifically. General manual handling guidelines without any specific domain of application were also included (\ie \textit{excluding papers only specifically not applicable to neurorehabilitation}). In addition, four main clinical stroke guidelines listed in Table \ref{guidelines} were consulted.

\begin{table}[htbp]
\centering
\setlength{\extrarowheight}{1.5pt}  
\setlength{\tabcolsep}{1.9pt} 
\vspace{-0.5em}
\caption{National Guidelines for Stroke Rehabilitation and Physiotherapy}
\label{guidelines}
\begin{tabular}{>{\raggedright\arraybackslash}p{8cm}l} \hline
Chartered Society of Physiotherapy: Guidance on Manual Handling in Physiotherapy &\cite{guideline_csp} \\
National Institute for Health and Care Excellence (NICE): Guidelines on Stroke Rehabilitation in Adults &\cite{guideline_nice} \\
World Stroke Organisation: Canadian Stroke Best Practice Recommendations~ & \cite{guideline_canada} \\
Royal College of Physicians: National Clinical Guideline for Stroke~ & \cite{guideline_rcp} \\ \hline
\end{tabular}
\vspace{-0.5em}
\end{table}

Factors guiding the physical therapist-patient interaction were extracted from the literature and classified by common themes, summarised in Table~\ref{clinical_phhi}.


\begin{table}[htbp]
\centering
\setlength{\extrarowheight}{1pt}  
\setlength{\tabcolsep}{2pt} 
\vspace{-0.5em}
\caption{Factors Guiding Physical Therapist-Patient Interaction in Clinical Literature and National Guidelines.}
\begin{tabular}{>{\centering\arraybackslash}p{1.2cm}p{5.3cm}>{\centering\arraybackslash}p{1.9cm}} \hline
\multicolumn{3}{l}{{\cellcolor[rgb]{0.757,0.898,0.961}}\textbf{Patient Response}} \\ \hline
\multirow{4}{1.5cm}{\textit{Gross Movement}} & Provide proximal stability and correct proximal movement patterns-coordination-quality &\cite{phhi_lennon,phhi_boccuni,phhi_stephenson,phhi_keel} \\ \cline{2-3}
 & Guide distal movement for functional practice &\cite{phhi_talvitie,phhi_lennon,phhi_kleynen} \\ \cline{2-3}
 & Align proximal with distal movement &\cite{phhi_lennon,phhi_boccuni} \\ \cline{2-3}
 & Help increase patient range of motion (ROM) while accounting for safe ROM limits &\cite{phhi_bialosky,guideline_rcp,guideline_canada} \\ \hline
\multirow{3}{1.5cm}{\textit{Muscle Activity}} & Assess muscle tones and stiffness to evalutate response to therapy &\cite{phhi_bialosky,phhi_keel} \\ \cline{2-3}
 & Relax abnormal muscle tones &\cite{phhi_lennon} \\ \cline{2-3}
 & Adjust muscle length and range or remove weight for efficient muscle activity &\cite{phhi_lennon,phhi_carr} \\ \hline
\multirow{3}{1.5cm}{\textit{Patient Perception}} & Align body to reduce pain perceived by patient &\cite{guideline_rcp,guideline_csp,guideline_nice,phhi_bialosky} \\ \cline{2-3}
 & Help patients experience the ease of movement &\cite{phhi_kleynen,phhi_bialosky} \\ \hline
\multicolumn{3}{l}{{\cellcolor[rgb]{0.761,0.945,0.784}}\textbf{Therapist Expertise}} \\ \hline
\multirow{3}{*}{-} & Adherence or equipoise to physiotherapy approaches.& \cite{phhi_lennon,phhi_bialosky} \\ \cline{2-3}
 & Clinical competency in manual patient handling. & \cite{guideline_csp,phhi_bialosky,phhi_johnson,guideline_rcp,guideline_canada}\\ \cline{2-3}
 & Expected patient's response towards applied force &\cite{phhi_loghmani,phhi_bialosky} \\ \hline
\multicolumn{3}{l}{{\cellcolor[rgb]{0.984,0.89,0.839}}\textbf{Training Context}} \\ \hline
\multirow{2}{*}{-~} & Physical environment for provision of training &\cite{phhi_loghmani,guideline_csp} \\ \cline{2-3}
 & Frequency of movement &\cite{guideline_csp} \\ \hline
\end{tabular}
\vspace{-0.5 em}
\label{clinical_phhi}
\end{table}

We see that general factors guiding physical interaction are described in the literature, with recent works in manual therapy outlining potential biomechanical, physiological and perceptual factors with a rudimentary account of how they interact \cite{phhi_bialosky,phhi_loghmani}. Yet, the interaction lacks a quantitative description: how much force, in which direction, and when it should be applied on the patient to induce better recovery.

\subsection{Robotic Approaches}
\label{exp_study}

A similar approach was taken to identify how robotic approaches models the physical therapist-patient interaction. An electronic Google Scholar search was performed using the terms: ``\textit{physical therapist–patient interaction}”, ``\textit{learning}", and ``\textit{rehabilitation robot}". The inclusion of the term ``\textit{learning}’’ stems from proposals in RHHI studies to model the physical therapist-patient interaction by having the therapist teach the robot through Learning-from-Demonstration (LfD) frameworks \cite{phrhi_vianello,phrhi_hasson}. Identified papers were screened for relevance to collecting, learning and reproducing the continuous physical therapist–patient interaction via a robot. Studies learning discrete therapist decisions (\ie increasing, decreasing and maintaining assistance) \cite{discrete_molle,discrete_martinez,discrete2_molle}, while relevant, were excluded from the extraction.

For each study, physical quantities measured from the robot as the therapist physically interacts with their patient were identified: position-velocity of the patient hand ($x_{p},\dot{x}_{p})$ and joints ($q_{p},\dot{q}_{p})$, forces applied on the robot by patient ($f_{p}$) or therapist ($f_{th}$), therapist-induced torques on patient ($\tau_{th}$), and movement time ($t$). These quantities are summarised in Table~\ref{robot_phhi} and organised in similar themes as the factors identified from the clinical literature (Table~\ref{clinical_phhi}). 

\begin{table}[htbp]
\centering
\setlength{\extrarowheight}{1pt}  
\setlength{\tabcolsep}{2pt} 
\vspace{-0.5em}
\caption{Measured Quantities in RHHI Experiments}
\begin{tabular}{c>{\raggedright\arraybackslash}p{4.3cm}>{\centering\arraybackslash}p{2.3cm}} \hline
\multicolumn{3}{l}{{\cellcolor[rgb]{0.757,0.898,0.961}}\textbf{Patient Response}} \\ \hline
\multirow{2}{*}{\textit{Gross Movement}} & Joint kinematics $q_{p}, \dot{q}_{p}$ &\cite{phrhi_just,lut_interaction_luciani,tpgmm_loh,gmm_interaction_sorkhabadi} \\ \cline{2-3}
 & Hand kinematics $x_{p}, \dot{x}_{p}$ &\cite{gmm_interaction_fong,pff_interaction_najafi,gmm_interaction_maaref} \\ \hline
\textit{Patient Effort} & Patient-applied forces $f_{p}$ &\cite{seds_interaction_martinez} \\ \hline
\multicolumn{3}{l}{{\cellcolor[rgb]{0.761,0.945,0.784}}\textbf{Therapist Expertise}} \\ \hline
\multirow{2}{*}{-} & Therapist-applied torques $\tau_{th}$  &\cite{phrhi_just,lut_interaction_luciani,tpgmm_loh,gmm_interaction_sorkhabadi} \\ \cline{2-3} 
 & Therapist-applied forces $f_{th}$ & \cite{gmm_interaction_fong,pff_interaction_najafi,gmm_interaction_maaref,seds_interaction_martinez} \\ \hline
\multicolumn{3}{l}{{\cellcolor[rgb]{0.984,0.89,0.839}}\textbf{Training Context}} \\ \hline
\multirow{2}{*}{-} & Time $t$ &\cite{gmm_interaction_maaref,gmm_interaction_sorkhabadi} \\ \cline{2-3}
 & Task conditions &\cite{tpgmm_loh} \\ \hline
\end{tabular}
\label{robot_phhi}
\vspace{-0.5em}
\end{table}



These quantifiable factors alone are insufficient to describe the applicability of the proposed models or whether they reflect clinical practice. How these models are intended to be applied and generalised across therapists, patients and exercises, should also be considered. All of the studies effectively learn a model specific to a patient (\ie \textit{a new model is trained for each patient}), a therapist (\ie \textit{each therapist trains their own model}) and a training context (\ie \textit{a new model is trained for each exercise}). One study \cite{tpgmm_loh} introduced ambiguity within context specificity by examining interactions reproduced across unseen variations after learning from selected task variations. A key finding: interactions generalised after learning from a subset of variations showed small deviations from the variability of therapist behaviour in the unseen variations. This suggests consistent interaction patterns across training conditions of similar context, extending the existence of therapist consistency assumed by \textit{Molle et al.} \cite{discrete2_molle} from discrete decision-making to continuous interactions.

The interaction between quantities is subsequently formulated as an internal model $g$, using patient response and training context to drive therapist expertise, and modelled using Learning-from-Demonstration (LfD) approaches to enable robot reproduction, summarised in Table \ref{lfd_lit}.
\begin{table} [htbp]
\centering
\setlength{\extrarowheight}{4pt}  
\setlength{\tabcolsep}{1pt} 
\caption{Types of Model Formulations for Learning Physical Therapist-Patient Interaction in RHHI Experiments}
\begin{tabular}{>{\raggedright\arraybackslash}p{2.7cm}>{\centering\arraybackslash}p{3.2cm}>{\centering\arraybackslash}p{2.8cm}} \hline
\textbf{Model Formulation} & \multicolumn{1}{c}{\textbf{Model-Free}} & \multicolumn{1}{c}{\textbf{Optimised Dynamics}} \\ \hline
$\tau_{th}=g(q_{p})$ & Look-Up Table (LUT) \cite{phrhi_just} & - \\ \hline
$f_{th}=g(x_{p})$ & - & Stiffness model \cite{gmm_interaction_fong} \\ \hline
$\tau_{th}=g(q_{p},\dot{q}_{p})$ & Task-Parameterised Gaussian Mixture Models \cite{tpgmm_loh}, LUT \cite{lut_interaction_luciani,tpgmm_loh} & - \\ \hline
$f_{th}=g(x_{p},\dot{x}_{p})$ & - & Potential field-velocity controlled model \cite{pff_interaction_najafi} \\ \hline
$\tau_{th}=g(t,q_{p},\dot{q}_{p})$ & - & Stiffness-damper model \cite{gmm_interaction_sorkhabadi}\\ \hline
$f_{th}=g(t,x_{p},\dot{x}_{p})$ & Gaussian Mixture Models \cite{gmm_interaction_maaref} & - \\ \hline
$\dot{f}_{th}=g(f_{th})\simeq g(f_{p}) $ & \multicolumn{1}{c}{-} & 1st order dynamics satisfying GAS \cite{seds_interaction_martinez} \\ \hline
\end{tabular}
\label{lfd_lit}
\end{table}

\subsection{Consensus and Gaps between Clinical Insights and Robotic Approaches}

\begin{figure*}[htbp]
    \centering
    \includegraphics[width=0.90\linewidth]{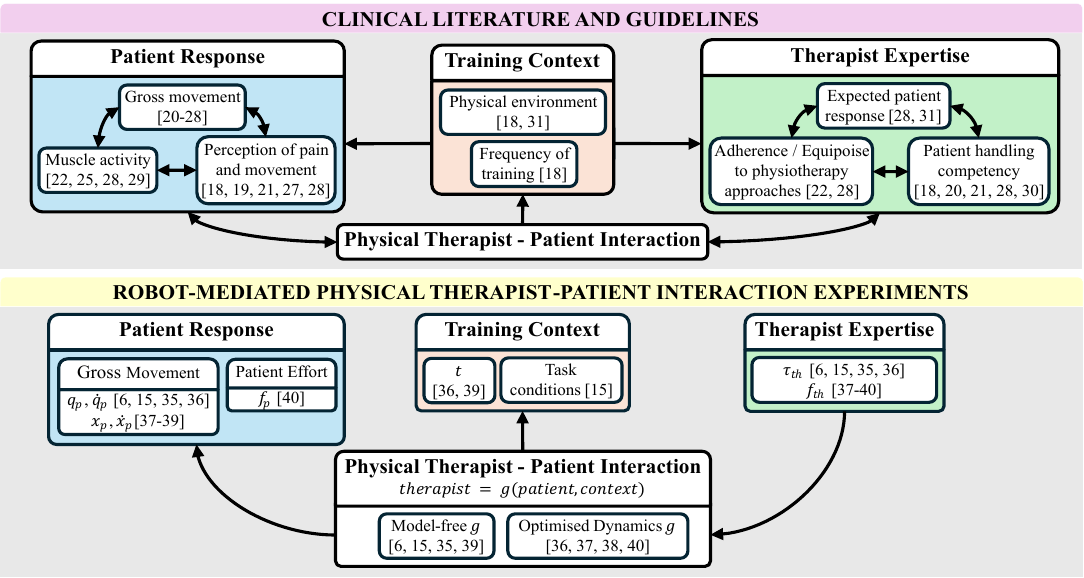}
    \caption{Top: Clinical insights on the factors influencing physical therapist-patient interactions. Bottom: Experimental studies in RHHI settings on learning physical therapist-patient interactions. Arrow points from the influenced element to the influencing element. Dual arrows denote a bidirectional influence.}
    \label{tam}
    \vspace{-0.5cm}
\end{figure*}

Fig.~\ref{tam} provides a graphical summary of the interaction between factors identified in Table \ref{clinical_phhi}, \ref{robot_phhi} and \ref{lfd_lit}, extending the manual therapy model \cite{phhi_loghmani,phhi_bialosky} to a neurorehabilitation and robotic perspective. We identify a consensus between clinicians and engineers: patient response (\ie \textit{gross movement, effort or muscle response}), training context (\ie \textit{time}) jointly drives therapist expertise (\ie \textit{applied force / torques}) within an internalised physical therapist-patient interaction (\ie \textit{$g$}). The tendency of the engineering models towards patient-, therapist-, and training context-specific modelling aligns with the personalised considerations each therapist has towards each patient that guide how they apply their individual expertise.

However, heterogeneity exists among experiments on which inputs best drive therapist expertise, be it the patient's hand or joint kinematics, time or combinations of it. Furthermore, experimental studies accounting for the patient's muscular and perceptual response in the modelled interaction remain scarce, with one attempt \cite{seds_interaction_martinez} utilising sensed patient-applied force to drive robot action during reproduction. More broadly, whilst clinicians recognise that patient response is bidirectionally coupled with therapist expertise --- as therapist actions are employed to modulate movement, muscle activity, and perception --- engineering models remain uni-directional. 



\section{Analysing Potential Factors for Learning Physical Therapist-Patient Interaction}
\label{lfd}

To more systematically analyse which of the identified factors best guide the physical therapist-patient interaction, we reanalysed an existing dataset of mock therapist--patient interactions involving three task-specific upper-limb exercises, each performed under six task conditions~\cite{tpgmm_loh}. 
We selected a nearest-neighbour Look-Up Table (LUT) as our general model because of its simplicity, intuitiveness and previously demonstrated reconstruction accuracy (compared to a more complex Task-Parameterised Gaussian Mixture Model (TP-GMM))~\cite{tpgmm_loh}. LUT estimates torque to be applied on the patient upper-limb by retrieving the recorded torque from the demonstration sample whose inputs match the query closest. We applied the same rule to  five different input sets (\ie \textit{our factors combinations}) and evaluated their reconstruction accuracy on held-out task variations, benchmarked against the variability across repeated demonstrations from the corresponding therapist.

\subsection{Quantifying Physical Therapist-Patient Interaction}
Supported by the clinical influence of proximal movement on therapist interactions, as identified in Table \ref{clinical_phhi}, we assume that joint-level quantities ($q_{p},\dot{q}_{p},\tau_{t}$) are sufficient to encapsulate Cartesian task-level information. Hence, physical therapist-patient interaction, given by patient movement response, training context and therapist expertise, is encapsulated as
\begin{equation}
\boldsymbol{\gamma}_{t} = [t,\boldsymbol{q}_{t}, \boldsymbol{\dot{q}}_{t}, \boldsymbol{\tau}_{t}]~\in \mathbb{R}^{1+3\cdot D},~t\in [0,T_n],
\end{equation}
where at time $t$, patient movement is represented by $\boldsymbol{q}_{t}$, $\boldsymbol{\dot{q}}_{t}\in\mathbb{R}^{D}$ denoting patient joint positions-velocities, and therapist action is represented by $\boldsymbol{\tau}_{t}\in\mathbb{R}^{D}$ denoting therapist-applied torques, for a $D$-DOF musculoskeletal model. A therapist-patient pair, indexed by $a\in[1,\ldots,A]$, performs task $e\in[1,\ldots,E]$ under each task variation $v\in[1,\ldots,V]$. Each variation is repeated $R$ times, indexed by $r\in[1,\ldots,R]$. A trial is uniquely identified by index $n=\{a,e,v,r\}$, spanning $T_n$ seconds each.

$\boldsymbol{\gamma}_{t}$ sampled at a fixed sampling period $\Delta t$ produces the discrete interaction vector $\boldsymbol{\gamma}_{n,j}$, where $j$ denotes the sample index within trial $n$. Trial $n$ consists of $J_n=T_n/\Delta t$ interaction samples collected over its duration $T_n$, forming the interaction profile $\Gamma_n$, given by
\begin{equation}
 \Gamma_n = [\boldsymbol{t}_{n},\boldsymbol{q}_{n}, \boldsymbol{\dot{q}}_{n}, \boldsymbol{\tau}_{n}] \in \mathbb{R}^{J_n \times (1+3\cdot D)},
 \label{int_vec}
\end{equation}
where $\boldsymbol{t}_{n}\in \mathbb{R}^{J_n \times 1}, \boldsymbol{q}_{n}$, $\boldsymbol{\dot{q}}_{n}$, and $\boldsymbol{\tau}_{n}\in \mathbb{R}^{J_n \times D}$ denote the time indices, patient joint position, velocity, and therapist-applied torque profiles over $J_n$ samples of trial $n$.

A task demonstration set $\boldsymbol{\Gamma}=[\boldsymbol{t},\boldsymbol{q},\boldsymbol{\dot{q}},\boldsymbol{\tau}]$ is obtained by vertically stacking $N=V\times R$ trials of $\Gamma_n$, given by
\begin{equation}
\boldsymbol{\Gamma} =  \begin{bmatrix} \Gamma_1 \\ \Gamma_2 \\ \vdots \\ \Gamma_N \end{bmatrix}  = [\boldsymbol{t}, \boldsymbol{q}, \boldsymbol{\dot{q}}, \boldsymbol{\tau}] \in \mathbb{R}^{J \times (1+3\cdot D)}, ~J=\displaystyle \sum_{n=1}^{N}J_n.
\end{equation}

\subsection{Mapping Patient Movement and Training Context to Therapist Expertise}
\label{input_list}
For therapist-patient pair $a$ and task $e$, we learn a therapist-patient-task-specific interaction model $g_{a,e}$ that maps patient movement response and training context to therapist expertise. Input combinations from Table \ref{lfd_lit} that utilises joint-level quantities were selected as follows:
\begin{itemize}
    \item joint position-driven ($\boldsymbol{\tau} = g_{a,e}(\boldsymbol{q})$)
    \item joint kinematics-driven ($\boldsymbol{\tau} = g_{a,e}(\boldsymbol{q}, \dot{\boldsymbol{q}})$)
    \item time-joint kinematics-driven ($\boldsymbol{\tau} = g_{a,e}(\boldsymbol{t},\boldsymbol{q}, \dot{\boldsymbol{q}})$)
\end{itemize}
Additionally, we include velocity-driven ($\boldsymbol{\tau} = g_{a,e}(\dot{\boldsymbol{q}})$) and time-driven ($\boldsymbol{\tau} = g_{a,e}(\boldsymbol{t})$) maps as an ablation study.

We employ a Look-Up Table (LUT) approach to learn an approximation $\hat{g}_{a,e}$. $\boldsymbol{\Gamma}$ is split into five LUTs, each with $\boldsymbol{\tau}$ and a separate combination of  $\boldsymbol{t},\boldsymbol{q},\boldsymbol{\dot{q}}$. 

\[
\begin{array}{l}
\boldsymbol{\Gamma}_1 = [\boldsymbol{q}, \boldsymbol{\tau}],~\boldsymbol{\Gamma}_2 = [\boldsymbol{\dot{q}}, \boldsymbol{\tau}],~\boldsymbol{\Gamma}_3 = [\boldsymbol{q}, \boldsymbol{\dot{q}}, \boldsymbol{\tau}]\\
\boldsymbol{\Gamma}_4 = [\boldsymbol{t}, \boldsymbol{q}, \boldsymbol{\dot{q}}, \boldsymbol{\tau}], ~\boldsymbol{\Gamma}_5 = [\boldsymbol{t}, \boldsymbol{\tau}] .
\end{array}
\]

Given a test input $(t_{j_\mathrm{test}}, \boldsymbol{q}_{j_{\mathrm{test}}}, \boldsymbol{\dot{q}}_{j_{\mathrm{test}}})$, elements are extracted to match the input structure of $\boldsymbol{\Gamma}_k, k \in[1,...,5]$, \ie $\boldsymbol{\Gamma}_1$ uses $\boldsymbol{q}_{j_{\mathrm{test}}}$ as its query vector, while $\boldsymbol{\Gamma}_4$ uses the full  $(t_{j_\mathrm{test}}, \boldsymbol{q}_{j_{\mathrm{test}}}, \boldsymbol{\dot{q}}_{j_{\mathrm{test}}})$. A nearest-neighbour search is performed in each LUT by computing the Euclidean distance between the query vector and all stored input vectors in $\boldsymbol{\Gamma}_i$. The therapist-applied joint torque $\boldsymbol{\tau}$ with the closest match is retrieved as the estimate $\boldsymbol{\hat{\tau}}_{j_{\mathrm{test}}}$, yielding one torque estimate from each LUT.
\subsection{Data Collection}

\subsubsection{Experimental Protocol}
Pairs of neurotypical physiotherapy trainees were recruited to role play both mock ``patient" and ``therapist". In one half-session, one trainee acted out three ``patient" personas and the other trainee interacts with the ``patient'' as the ``therapist". Roles exchange at the end of each half-session. Each patient persona performs a series of sub-tasks with six variations each, described in Table \ref{sbmvmt} and illustrated in Fig. \ref{mocap}A. All procedures were approved by the Melbourne Health Human Research Ethics Committee ($\#31992$), and written informed consent was obtained prior the investigations. Full details of each ``patient" diagnosis, tasks and variations are given in \cite{tpgmm_loh}. 

\begin{table}[!htbp]
\centering
\setlength{\extrarowheight}{1pt}  
\setlength{\tabcolsep}{1.9pt} 
\caption{Patient personas (P$\#$) with associated task descriptions.}
\vspace{-7pt}
\label{sbmvmt}
\begin{tabular}{llllp{6.5cm}} 
\cline{3-5}
                       &  & \multicolumn{3}{c}{Task Description}                                                                                                     \\ 
\hhline{~~---}
\multicolumn{1}{c}{P1} &  & {\cellcolor[rgb]{0.753,0.753,0.753}}Task                        & \multicolumn{2}{l}{Reaching towards a cup and return}                  \\ 
\hhline{~~---}
                       &  & {\cellcolor[rgb]{0.753,0.753,0.753}}                            & 1-1 & Move wrist from home (TP0) to cup (TP1)                          \\
                       &  & \multirow{-2}{*}{{\cellcolor[rgb]{0.753,0.753,0.753}}Sub-tasks} & 1-2 & Move wrist from cup (TP1) to home (TP2)                          \\ 
\cline{3-5}
\noalign{\vspace{6pt}}
\hhline{~~---}
\multicolumn{1}{c}{P2} &  & {\cellcolor[rgb]{0.753,0.753,0.753}}Task                        & \multicolumn{2}{l}{Using utensils to transport food}                   \\ 
\hhline{~~---}
                       &  & {\cellcolor[rgb]{0.753,0.753,0.753}}                            & 2-1 & Move wrist from home (TP0) to hold spoon (TP1)                   \\
                       &  & {\cellcolor[rgb]{0.753,0.753,0.753}}                            & 2-2 & Move spoon (TP1) to rice bowl (TP2) and scoop                    \\
                       &  & {\cellcolor[rgb]{0.753,0.753,0.753}}                            & 2-3 & Move spoon (TP2) to plate (TP3) and finish pouring               \\
                       &  & \multirow{-4}{*}{{\cellcolor[rgb]{0.753,0.753,0.753}}Sub-tasks} & 2-4 & Move spoon (TP3) to home (TP4)                                   \\ 
\cline{3-5}
\noalign{\vspace{6pt}}
\hhline{~~---}
\multicolumn{1}{c}{P3} &  & {\cellcolor[rgb]{0.753,0.753,0.753}}Task                        & \multicolumn{2}{l}{Pour water from a jug}                              \\ 
\hhline{~~---}
                       &  & {\cellcolor[rgb]{0.753,0.753,0.753}}                            & 3-1 & Move wrist from home (TP0) to hold jug (TP1)                     \\
                       &  & {\cellcolor[rgb]{0.753,0.753,0.753}}                            & 3-2 & Move jug (TP1) to rice bowl (TP2) and finish pouring set amount  \\
                       &  & {\cellcolor[rgb]{0.753,0.753,0.753}}                            & 3-3 & Move jug (TP2) and release at original jug position (TP3)        \\
                       &  & \multirow{-4}{*}{{\cellcolor[rgb]{0.753,0.753,0.753}}Sub-tasks} & 3-4 & Move wrist (TP3) to home (TP4)                                   \\
\hhline{~~---}
\end{tabular}
\end{table}

\vspace{0.4em}
\subsubsection{Experimental Setup}
The patient's upper-body joint positions, $\boldsymbol{q}_{n,j} \in \mathbb{R}^{D=10}$ in sample $j$ of trial $n$ are measured using the XSENS Awinda motion capture system (XSENS, Netherlands). The pelvis to wrist joints are modelled after the MVN Biomechanical Model~\cite{XSENS} as a four-link 10-DOF serial manipulator. 

\begin{figure}[!htbp]
\centering
\includegraphics[width=0.8\columnwidth]{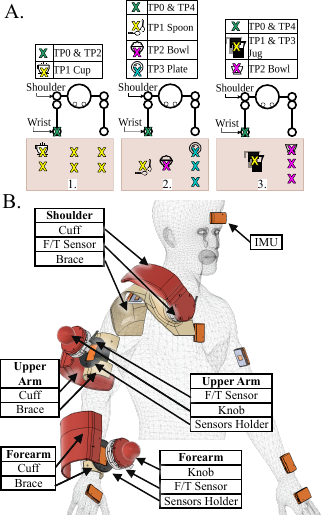}
\caption{A: Task-specific exercise performed in each persona. TPs are the start-end points of the sub-tasks. B: Wearable system to measure therapist force on the patient's body and placement of sensors on the wearer’s body. } 
\label{mocap}
\vspace{-1em}
\end{figure}

Interaction between the patient upper-body and therapist hands are measured by 6-DOF RFT80-6A01 force-torque sensors (Robotous, Seongnam, South Korea) attached to custom cuffs on the shoulder, upper-arm and forearm. $\{\boldsymbol{w}_{i,n,j} \in \mathbb{R}^{6}\}_{i=1,2,3}$ represents the wrenches sample of all three force sensors. Measurements are sampled at $100Hz$. The system is shown in Fig. \ref{mocap}B.

\vspace{0.4em}
\subsubsection{Data Processing and Alignment}
 $\boldsymbol{\dot{q}}_{n}$ is approximated numerically with the forward difference of $\boldsymbol{q}_{n}$. $\boldsymbol{q}_{n}$ and $\{\boldsymbol{w}_{i,n}\}_{i=1,2,3}$  are filtered with a low-pass filter cut-off at $10 Hz$ and $\boldsymbol{\dot{q}}_{n}$ is filtered with a cut-off at $1.5 Hz$ to remove the residual high frequency component. Joint torque profiles from each $i^{th}$ interaction point $\boldsymbol{\tau}_{i,n}$ are computed using the $i^{th}$ force sensor's $\boldsymbol{w}_{i,n}$ and Jacobian $H_{i,n}$, then summed to obtain $\boldsymbol{\tau}_{n}$. 

To compare repetitions in each therapist-patient-task-variation $\boldsymbol{\Gamma}_{\zeta = \{a,e,v\}} = \Gamma_{n=\{\zeta,r\}},~\forall r \in [1,\dots,4]$ of different durations, joint-kinematic profiles is temporally aligned using Dynamic Time Warping (DTW) \cite{dtw_sempena} and alignment applied to the sampled time and torque profiles. Variations of a therapist-patient-task $\boldsymbol{\Gamma} = \boldsymbol{\Gamma}_{\zeta=\{a,e,v\}},~\forall v \in [1,\dots,6]$ after alignment are normalised to a common $[0,1]$ time scale. 

\subsection{Data Analysis}
\subsubsection{Variation Split and Monte Carlo Sampling}
For each ``therapist-patient" pair, three of the six variations in each task are held out as unseen test variations to evaluate the generalisation of each input combination. Training and test sets are drawn from twenty $\binom{6}{3}$  train-test combinations, and each split undergoes four Monte Carlo samplings, where one of the four repetitions per training variation is withheld. Five $g_{a,e}$ models corresponding to the input combinations defined in Section \ref{input_list} is fitted during each train-test-Monte Carlo configuration. Test inputs from the unseen variations are used to reconstruct the therapist-applied torque profiles $\boldsymbol{\hat\tau}_n$.

\vspace{0.4em}
\subsubsection{Outcome Measures}
\begin{figure}[htbp]
\centering
\vspace{-0.5em}
\includegraphics[width=0.65\columnwidth]{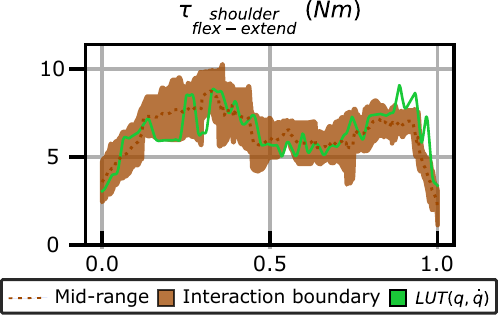}
\caption{Variability of therapist behaviour, $\boldsymbol{\tau}_{\zeta = \{18,2,1\}}$ in the shoulder flexion-extension. The dotted line is the mid-range profile, the shaded region is the interaction boundaries, and the green line is the reconstructed torque from $LUT (\boldsymbol{q},\boldsymbol{\dot{q}})$ for $\boldsymbol{\tau}_{n = \{18,2,1,3\}}$.} 
\label{recon}
\vspace{-0.5em}
\end{figure}

The following outcome measures, referencing  Eq. 14~-~17  from \textit{Loh et al.} \cite{tpgmm_loh}, account for limited number of repetitions when evaluating $\boldsymbol{\hat\tau}_n$ against the variability of therapist behaviour for that variation, given as $\boldsymbol{\tau}_{\zeta= \{a,e,v\}} = \boldsymbol{\tau}_{n=\{\zeta,r\}},~\forall r \in [1,\dots,4]$. Fig. \ref{recon} shows $\boldsymbol{\tau}_{\zeta}$ and $\boldsymbol{\hat\tau}_n$ reconstructed with a LUT driven by $\boldsymbol{q},\boldsymbol{\dot{q}}$ to help illustrate the outcome measures. 

\begin{itemize}
    \item \textit{Normalised average reconstruction error $\boldsymbol{\epsilon}_{n}$}: measures the average deviation of $\boldsymbol{\hat\tau}_n$ from the mid-range profile of $\boldsymbol{\tau}_{\zeta}$, normalised by the interaction boundary. 
    \item \textit{Normalised peak torque difference $\Delta\boldsymbol{\tau}_{n,\mathrm{peak}}$}: measures the average deviation of $\boldsymbol{\hat\tau}_n$'s peak torque from $\boldsymbol{\tau}_{\zeta}$'s mid-range peak torque, normalised by the peak torque range. 
    \item \textit{Coverage} $C_n~(\%)$: measures how often $\boldsymbol{\hat\tau}_n$ stay within the interaction boundary as a normalised time percentage.
\end{itemize}

\subsubsection{Statistical Analysis} Outcome measures values were averaged across ten different DOFs and samples of all train-test combinations, resulting in one sample per candidate method per patient persona per outcome measure for each trainee in the generalisation (unseen variations) cases. Outliers, outside of 1.5IQR, were removed. 

Each outcome measure is fitted to a linear mixed-methods model and residuals tested for normality. A repeated-measures ANOVA analysing the effect of candidate methods is performed. Greenhouse-Geisser correction is applied upon violation of Mauchly’s sphericity test. Where appropriate, post-hoc analysis tests the pairwise comparison between candidate methods with Holm corrections to reduce false negatives.

\subsection{Results}
\begin{figure*}[htbp]
    \centering
    \includegraphics[width=0.85\linewidth]{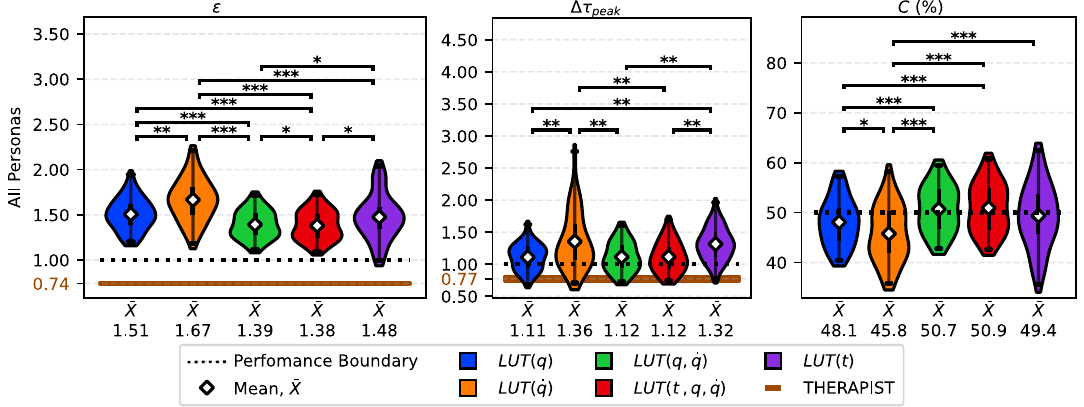}
    \caption{Distribution of outcome measures and pairwise significance between candidate methods in all personas for the generalisation case. Insignificant pairwise comparisons are omitted. The mean and range of the observed within-therapist-variation deviation against the therapist’s own mid-range behaviour is referenced as a brown bar. $^{*}p<0.05,~^{**}p<0.01,~^{***}p<0.001$.}
    \label{results}
    \vspace{-1em}
\end{figure*}

Data from 14 physiotherapy trainees were analysed, and we present the results of the repeated-measures ANOVA in Table~\ref{rm-anova}. Distribution of the outcome measures in each method and the significance of each pairwise comparison is shown in Fig. \ref{results}. 

\begin{table}[htbp]
\centering
\setlength{\extrarowheight}{1pt}  
\setlength{\tabcolsep}{1.9pt} 
\vspace{-0.2cm}
\caption{Repeated-measures ANOVA for Effects of Method.}
\label{rm-anova}
\begin{threeparttable}
\begin{tabular}{clrrrrrl} \cline{3-8}
 &  & \multicolumn{6}{c}{RM-ANOVA} \\ \cline{3-8}
 &  & \multicolumn{6}{c}{Method} \\ \cline{1-1}\cline{3-8}
Measure &  & \multicolumn{1}{c}{SS} & \multicolumn{1}{c}{df1} & \multicolumn{1}{c}{df2} & \multicolumn{1}{c}{MS} & \multicolumn{1}{c}{F} & P-val \\ \cline{1-1}\cline{3-8}
$\epsilon$ &  & 2.216 & 4 & 52 & 0.554 & 40.428 & $<$0.001*** \\ \cline{1-1}\cline{3-8}
$\Delta\tau_{peak}$ &  & 2.512 & 4 & 52 & 0.628 & 22.811 & $<$0.001*** \\ \cline{1-1}\cline{3-8}
$C(\%)$ &  & 754.07 & 4 & 52 & 188.517 & 30.466 & $<$0.001*** \\ \cline{1-1}\cline{3-8}
\end{tabular}
\begin{tablenotes}
    \small
    \item $^{*}p<0.05,~^{**}p<0.01,~^{***}p<0.001$
\end{tablenotes}
\end{threeparttable}
\vspace{-0.4cm}
\end{table}

\section{Discussion}
\label{disc}
Section \ref{disc} discusses the performance of each input combination in driving physical therapist-patient interaction and reconciles it with the literature in Section \ref{litrev}.

\subsection{Ablation Analysis of Spatial and Temporal Information in Learning Physical Therapist-Patient Interaction}
From Fig. \ref{results}, all input combinations reproduced interactions that lie outside the variability of therapist behaviour $(> 1)$. However, only $(\boldsymbol{q},\boldsymbol{\dot{q}})$ and $(\boldsymbol{t},\boldsymbol{q},\boldsymbol{\dot{q}})$ showed performance in the three outcome measures consistent with the LUT results in \cite{tpgmm_loh}, even when fewer training variations are provided. 

The factors $\boldsymbol{t}$, $\boldsymbol{q}$ and $\boldsymbol{\dot{q}}$, when used independently, displayed a significant degradation in reproduction fidelity when compared against combined use, indicated by their higher $\epsilon,~\tau_{peak}$ and lower $C$ average. This observation suggests that independent spatial, velocity and temporal information are not sufficient to capture the interaction across variations. While the independent use of $\boldsymbol{t}$ performs better than $\boldsymbol{q}$ and $\boldsymbol{\dot{q}}$, its larger spread across outcome measures indicates less consistent performance compared to $(\boldsymbol{q},\boldsymbol{\dot{q}})$ and $(\boldsymbol{t},\boldsymbol{q},\boldsymbol{\dot{q}})$.

Combined use, $(\boldsymbol{q},\boldsymbol{\dot{q}})$ and $(\boldsymbol{t},\boldsymbol{q},\boldsymbol{\dot{q}})$, showed significantly better performance over independent use, indicated by its lowest $\epsilon,~\tau_{peak}$ and highest $C$ average. This observation indicates that interconnections between spatial, velocity and temporal information may be necessary to extract interactions that lie closest to the variability of therapist behaviour for unseen conditions. Minimal to no significant differences exists between $(\boldsymbol{q},\boldsymbol{\dot{q}})$ and $(\boldsymbol{t},\boldsymbol{q},\boldsymbol{\dot{q}})$, indicating velocity, as the rate of change in spatial information, has sufficient temporal information to learn the interaction for unseen variations.

\subsection{Clinical Support for the Combined Use of $\boldsymbol{q}$ and $\boldsymbol{\dot{q}}$}
\label{proof}
From the Gross Movement theme in Table \ref{clinical_phhi}, the use of $\boldsymbol{q}$ to learn the physical therapist-patient interaction is supported by therapists' aim to increase patient range of motion \cite{phhi_bialosky,guideline_rcp,guideline_canada}. The use of $\boldsymbol{\dot{q}}$ is similarly supported by the physical correction of movement patterns, coordination, and quality \cite{phhi_lennon,phhi_boccuni,phhi_stephenson,phhi_keel}, given its role in characterising movement patterns either as a standalone metric \cite{velocity_move_pattern_murphy} or in kinematic synergies \cite{velocity_move_pattern_tang,velocity_move_pattern_zhang}. Moreover, clinical observations show that therapists use physical interaction to guide proximal--distal movement \cite{phhi_lennon,phhi_boccuni,phhi_talvitie,phhi_kleynen}, which involves both posture ($\boldsymbol{q}$) and mobility ($\dot{\boldsymbol{q}}$). This suggests that, taken together, $\boldsymbol{q}$ and $\dot{\boldsymbol{q}}$ capture the patient's spatiotemporal state needed to drive the therapist-applied interaction.

\subsection{Where does the Study Stand in Similar Literature?}
To understand physical therapist-patient interaction is to first identify what influences a therapist’s choice to intervene and physically guide the patient’s movement\cite{phhi_bialosky,phhi_loghmani,discrete2_molle}. Attempts were made to outline the interactions between biomechanical, biological and perceptual factors of therapist expertise and patient response in manual therapy \cite{phhi_bialosky,phhi_loghmani}; however, the quantitative link between them remains unclear.

\textit{Molle et al.} \cite{discrete2_molle} attempted to define this link by correlating three discrete therapist decisions when tuning robot assistance with patient movement, physiological and perceptual response indicators after movement completion. Interestingly, movement indicators showed marginal correlation with changes in therapist decisions. However, only active movement time denoting smoothness were considered for the movement indicators, whereas therapists have multi-faceted considerations for patient movement, such as proximal-distal movement coordination, stability, and patterns. 

Here, we extend \textit{Molle et al.}'s direction \cite{discrete2_molle} towards learning a continuous interaction. We investigated which movement or context inputs best drive the therapist-applied torques, showing that combined use of  $(\boldsymbol{q},\boldsymbol{\dot{q}})$ performs closest to a therapist in unseen scenarios, aligning with the clinical observations as noted in Section \ref{proof}.

\subsection{Limitations and Future Work}
Section \ref{litrev} presents a narrative review identifying the clinical factors that govern how and why therapists physically interact with patients in neurorehabilitation, and reconciles these factors with existing experimental RHHI studies on learning physical therapist–patient interaction. To the best of our knowledge, the selected literature represents the available evidence on this topic; however, a formal systematic review supported by meta-analysis is needed to draw definitive conclusions.


Section III complements the review by testing which measures of patient movement and task context best reconstruct therapist-applied joint torques on unseen task variations. We used the same Look-Up Table method for all input sets such that the comparison focuses on the choice of inputs. As the dataset involved role-play across a limited set of upper-limb tasks, the findings provide only preliminary evidence for signals to employ in modelling physical therapist-patient interaction. We also acknowledge the absence of data representing the patient's physiological and perceptual response, such as pain or discomfort. An open question is whether incorporating these responses improves models of hands-on guidance during neurorehabilitation.

\bibliographystyle{Biblio/IEEEtran}  
\bibliography{Biblio/bibliography}  %

\end{document}